\documentclass{template} 
\newcommand{\Rthree}{R³}

\definecolor{editorblue}{HTML}{145D80}
\definecolor{editorpale}{HTML}{E9F3F7}
\definecolor{taskgray}{HTML}{495665}
\definecolor{taskpale}{HTML}{F0F2F4}
\definecolor{metricblue}{HTML}{E4F3FC}
\definecolor{gainink}{HTML}{146E42}
\definecolor{lossink}{HTML}{AB3039}
\newcommand{\upchange}[1]{\hspace{.35em}\textcolor{gainink}{(\ensuremath{+}#1)}}

\title{\Rthree{} = RSI Freedom?\\
One Model, Three Roles, and the Ability to Improve the Improver}

\author[*3]{Shenxi Wu}
\author[*1,2]{Zihe Ji}
\author[1]{Xuansheng Wu}
\author[4]{Yaojie Lu}
\author[5]{Tao Gui}
\author[3]{Dahua Lin}
\author[5]{Qi~Zhang}
\author[5]{Yugang Jiang}
\author[1]{Bowen Zhou}
\author[{\textdagger}1]{Zhecan Wang}

\affil[1]{Shanghai AI Laboratory}
\affil[2]{Zhejiang University}
\affil[3]{The Chinese University of Hong Kong}
\affil[4]{Institute of Software, Chinese Academy of Sciences}
\affil[5]{Fudan University}

\begin{abstract}

The Darwin G\"odel Machine lets agents rewrite their own code.
HyperAgents lets them rewrite how they improve themselves.
Weight-space programming lets language models rewrite neural network weights.
\emph{Can a model rewrite its own weights to become better at rewriting weights?}
We introduce \Rthree{}, a framework for recursive self-improvement (RSI) in which one model plays three nested roles---it solves a task, improves the solver, and improves the improver.
\Rthree{} turns weight-space programming on itself, making the ability to improve models an explicit target of evolution.
The editor that best repairs the solver rewrites its own weights to produce the next generation.
We instantiate all three roles with \texttt{Qwen3.8-27B}.
Over three generations, mean repair scores on MATH-Hard and BBH rise by 56.8\% on the selection panel and by 8.3\% with fresh sampling seeds, while the editor's own thinking-mode accuracy changes by at most 0.5 percentage points.
An editor evolved solely on small control networks transfers to an unseen control environment and, more surprisingly, to mathematics.
Its edit raises a 9B solver's accuracy on 490 held-out math problems by 2.24 percentage points, compared with 0.82 for a math specialist that scores higher when solving them directly.
Given identical 27B weights to edit, a math-evolved model also produces a better editor than its ancestor does in a one-step test on the math development panel.
These results point toward \emph{RSI freedom}---the possibility of turning any reliably scored task into an environment for recursive self-improvement.
The task defines what counts as progress.
The model evolves the ability to keep making it.
\end{abstract}

\begin{document}
\maketitle
\begingroup
  \renewcommand{\thefootnote}{\fnsymbol{footnote}}
  \footnotetext[1]{Shenxi Wu and Zihe Ji contributed equally to this work as co-first authors and are listed in random order.}
  \footnotetext[2]{Corresponding author: Zhecan Wang (\href{mailto:olinzhecanwang@gmail.com}{olinzhecanwang@gmail.com}).}
\endgroup
\section{Introduction}

Which model would you ask to improve a math solver---a math specialist or a model that spent four generations repairing controllers for simulated cars and pendulums?
On 490 held-out DAPO-Math problems, the specialist scored higher when both models answered directly (83.98\% vs.\ 82.98\% accuracy).
We then asked each model to edit a copy of the same 9B solver and selected one edit per model on a separate set.
When the edited solvers answered the original 490 questions, \emph{the ranking reversed}.
Relative to the unedited solver, the specialist's patch yielded 16 more correct answers in 1,960 attempts.
The control editor's patch yielded 44 more (Table~\ref{tab:math-transfer}).

The distinction matters for recursive self-improvement (RSI)~\cite{good,goedel}, where the model selected in one round may write the next update.
A model can inherit four useful edits without becoming any better at writing a fifth.
We use \textbf{meta--task alignment} to describe how closely the skills rewarded by selection match those needed to produce a better successor.
\emph{Can we create this alignment even when solving the task bears little resemblance to improving a model?}

\begin{figure}[t]
  \centering
  \includegraphics[width=1\linewidth]{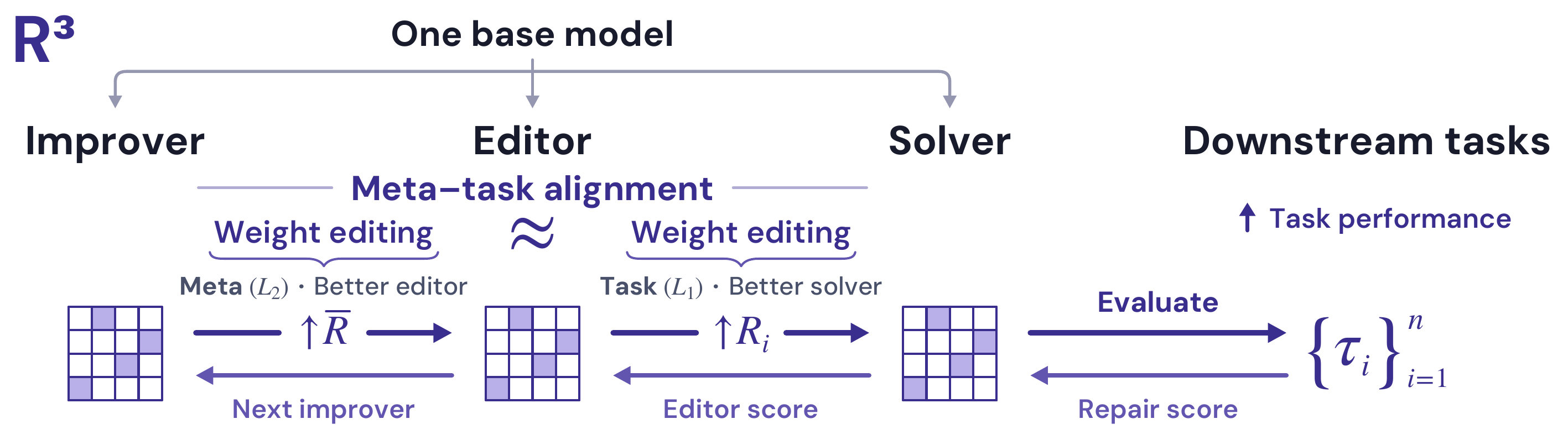}
  \caption{\textbf{Meta--task alignment in \Rthree{}.} One base model plays three roles. The editor changes a solver's weights to raise the repair score \(R_i\) on task \(\tau_i\). The improver applies the same skill to a copy of itself to produce an editor with a higher mean score \(\bar R\) across tasks. The \(\approx\) marks the overlap in the skills required for the two edits. The best candidate becomes the next improver if its mean exceeds the parent's.}
  \label{fig:framework}
\end{figure}

In the Darwin G\"odel Machine, an agent uses its coding skills both to fix bugs and to improve its tools~\cite{dgm}.
HyperAgents makes the improvement procedure itself editable~\cite{hyperagents}.
With weight-space programming (WSP), language models write code that modifies neural network weights~\cite{sparks,weightbench,selfrewrite}.
In SELFWRITE, the checkpoint selected for math accuracy writes the next weight update~\cite{selfwrite}.
Math accuracy alone leaves the quality of that next edit untested.

\Rthree{} moves the alignment problem up one level.
The task supplies the score. The ability to improve models becomes the target of evolution.
\emph{We select a model for how well it edits a solver's weights, then ask it to edit its own.}
One base model plays three nested roles (Figure~\ref{fig:framework}).
When the \emph{solver} (L0) gets a math problem wrong, the \emph{editor} (L1) inspects the failed solution and writes a weight update.
If the repair fails, the model now has a second kind of error to examine---its own failed attempt to improve the solver.
As the \emph{improver} (L2), it uses records of failed repairs to propose low-rank updates to copies of itself, creating candidate editors.

Much as STOP evaluates an optimizer through the programs it improves~\cite{stop}, we evaluate editors through the solvers they repair.
Each candidate edits a fresh solver copy. We measure failures corrected, successes preserved, and repair costs.
The best candidate becomes the next improver only if its mean repair score exceeds the parent's.
Only the editor's weight changes carry forward.

\paragraph{One model, three roles.}
We initialize the solver, editor, and improver with identical \texttt{Qwen3.8-27B} weights.
Over three generations, the mean repair score on MATH-Hard~\cite{hendrycks2021math} and BBH~\cite{suzgun2023bbh} rises by 56.8\% on the selection runs.
On the same problems with fresh sampling seeds, the first two generations score below the original editor and the third scores 8.3\% above it.
The third generation's own accuracy with thinking enabled changes by at most 0.5 percentage points on either benchmark.

\paragraph{From transfer across domains to transfer across roles.}
We also evolve editors for four generations on small control policies and, in separate searches, on a 2B model for math and code generation.
The control editor transfers to an unseen environment, Acrobot, and to the 9B math solver above.
Recursion tests a different kind of transfer.
The editor and improver both diagnose failures, inspect weights, and write updates.
Their tasks align only approximately. One must produce a better solver, the other a better editor.

\paragraph{Could the fourth generation write a better first generation?}
We give the fourth-generation math editor the same initial 27B weights its ancestor edited in round one.
After one update, we ask both versions of the first generation to repair the same 2B math solver.
On the 12 original development sessions, the new editor earns a higher mean repair score than the first-generation editor (0.1824 vs.\ 0.1763, Table~\ref{tab:llm-proposer-swap}).
Whether this one-step advantage compounds across generations remains open.

A simulator can tell us whether a car reaches the top of a hill.
It offers no instructions for improving a 27B language model.
Yet the car's progress helped select the editor that later improved a math solver.
This is the promise of \emph{RSI freedom}.
Given an editable solver and a reliable measure of progress, the downstream task can change while the recursive task stays the same---\emph{improve the model that writes the next update}.

\section{Related Work}

\paragraph{Weight editing.}
An edit can start with a single request, such as changing the answer to a factual question. MEND learns to turn the gradient from one corrected example into a local weight update~\cite{mend}. ROME calculates a rank-one change to a feed-forward layer to replace a factual association~\cite{rome}. More recent benchmarks give a language model access to the target weights and ask it to work out the change. IWIBench tests whether an editor can change a smaller language model's behavior while preserving its other capabilities~\cite{iwibench}. WeightBench includes faulty control policies and tests the editor by running the policy after repair~\cite{weightbench}. We use its control tasks to compare the repairs that successive editors make to the same faulty policies.

\paragraph{Improving another model (AI for AI).}
A teacher can supply the targets for training a separate student. In knowledge distillation, these targets are the probabilities assigned by the teacher or an ensemble~\cite{distillation}. Orca trains a 13B model on explanations from GPT-4, with ChatGPT as an intermediate teacher~\cite{orca}. An external model can also change how the student learns. \citet{learnedoptimizer} train an LSTM to compute parameter updates for another network. AI4AI-Bench gives an agent a training repository, reruns the algorithm it submits, and scores the resulting model~\cite{ai4ai}. Our inner loop likewise scores one model by the change it makes to another. Recursion enters when the editor changes its own weights and the edited checkpoint takes over.

\paragraph{Recursive self-improvement.}
Code-editing systems differ in how they evaluate a proposed change. In SICA and the Darwin G\"odel Machine, an agent edits its own software and the resulting agent is evaluated on coding tasks~\cite{sica,dgm}. STOP tests a rewritten optimizer through the programs it produces~\cite{stop}. HyperAgents allows changes to both a task agent and the program that improves it~\cite{hyperagents}. Escher-Loop ranks optimizers by the performance of the agents they generate~\cite{escher}. AIDE\(^{2}\) tests the proposer directly by giving the original and evolved research agents the same starting agent to improve. Across three runs per proposer, the mean final scores were 0.782 for the original and 0.780 for the evolved agent~\cite{aide2}.

A second line of work carries changes in network weights. Self-referential networks learn to modify a weight matrix while processing a sequence~\cite{irie}. SEAL generates its own training data and update instructions, then applies them through fine-tuning~\cite{seal}. Language models have also written weight changes that improve their own math accuracy~\cite{selfrewrite} or task completion in a household simulator~\cite{embodied}. SELFWRITE is the closest comparison. Over five generations, Qwen3.8-27B proposes low-rank patches, and the checkpoint selected for math accuracy writes the next patch~\cite{selfwrite}. Self-WSP also compares a frozen editor with an evolving one and reports similar average GSM8K gains when the list of editable tensors is shuffled~\cite{selfwsp}. In our experiments, the score comes from the target models---control policies, a smaller 2B language model, and an equal-scale copy of the 27B model itself---that each checkpoint repairs. We compare evolved and base proposers in a one-step test in Section~\ref{sec:proposer-comparison} (Table~\ref{tab:llm-proposer-swap}); whether proposer gains persist across multiple rounds remains open.

\section{Method}
\label{sec:method}

\begin{figure*}[t]
  \centering
  \includegraphics[width=\textwidth]{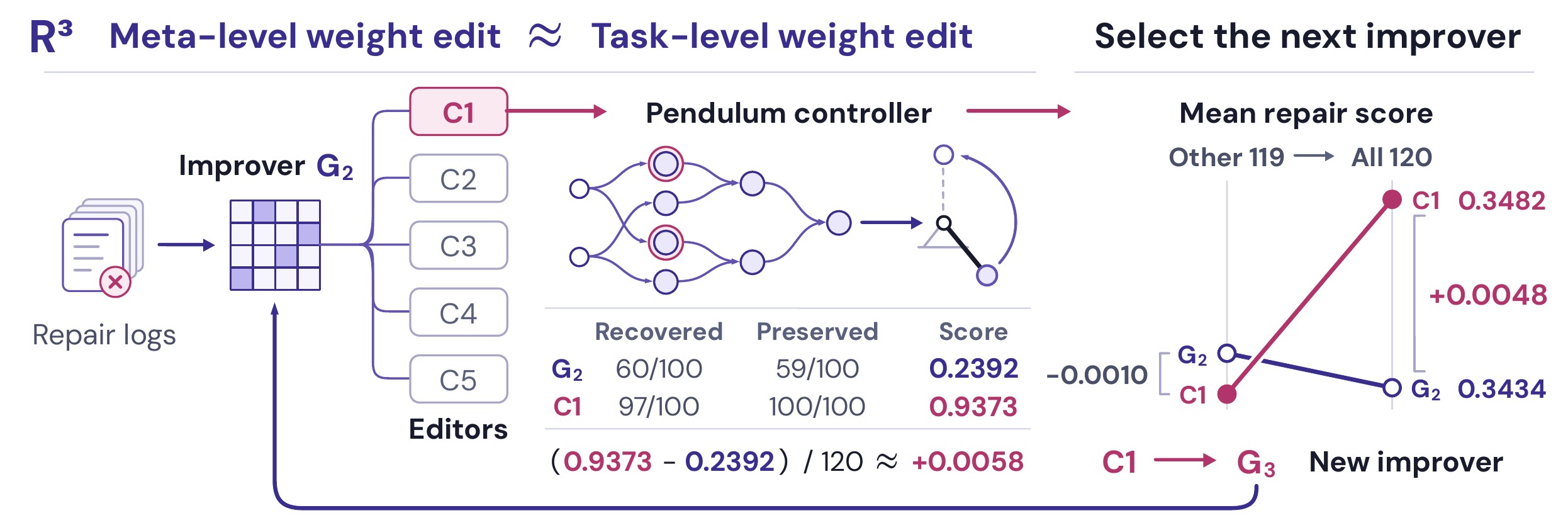}
  \caption{\textbf{Meta--task alignment in one round of \Rthree{}.} \(G_2\) edits copies of itself to produce five candidates. C1 changes ten weights (edges) and two biases (double rings) in the Pendulum controller. The score rewards recovery and penalizes lost successes, larger edits and extra trials. The two lines show how including this repair reverses the ranking of the two leading editors. C1 becomes \(G_3\) and writes the next self-edit.}
  \label{fig:loop}
\end{figure*}

In \Rthree{}, the repair score \(R_i\) measures the effect of an editor's weight update on a solver. Its mean across tasks, \(\bar R\), determines which editor will write the next self-edit. Figure~\ref{fig:framework} shows all three roles with copies of one base model. Figure~\ref{fig:loop} traces a round in which a small MLP controller serves as the solver.

\subsection{Outer Loop: Editing the Editor}

At generation \(t\), the parent plays two roles. Its checkpoint \(\theta_t\) generates every proposal, and a separate copy of that checkpoint receives each proposed update. For proposal \(k\), we supply a set \(E_t^{(k)}\) of the parent's own unsuccessful repairs, sampling across control environments to expose different failures. Each record includes the task, the parent's replies, Python calls and outputs, and the final score. The parent can trace a failure back to a particular step, such as a calculation that raised an error before a patch was saved.

Let \(g_{\mathrm{MLP}}\) be the goal of improving mean controller repair score. In proposal session \(k\), the parent reads its exposed weights and writes Python to construct an update,
\begin{equation}
  \Delta_t^{(k)}
  \sim \mathcal W^{\mathrm{out}}_{\theta_t}
  (\theta_t,g_{\mathrm{MLP}}; E_t^{(k)}).
  \label{eq:proposal}
\end{equation}
For each permitted MLP output matrix \(W\) it selects, the parent supplies two thin factors \(B\) and \(A\) defining a norm-bounded update \(W'=W+BA\). We append these factors to the parent's adapter~\cite{lora} without gradient-based training. In Figure~\ref{fig:loop}, \(G_2\) could edit block~0, block~63, or both. After reviewing four failed repairs, it chose a rank-64 update to block~63 alone for C1.

\subsection{Inner Loop: Measuring an Editor}

The six hidden units shown in Figure~\ref{fig:loop} were inactive before C1's edit. Together they now adjust the motor torque using the sine of the pendulum angle and the scaled angular velocity. We measure how often the pendulum swings up and balances from previously failing starts (\emph{recovered}) and previously successful starts (\emph{preserved}).

For each task \(\tau_i\) in \(D=\{\tau_i\}_{i=1}^{n}\), the editor receives the controller architecture, weights \(\phi_i\), a repair goal \(g_i\), and evidence \(e_i\) containing one trajectory per fault. An editor \(E\) with weights \(\theta\) can inspect activations and run \(n_i(\theta)\) simulator trials before submitting a sparse patch \(\delta_i(\theta)\). We apply it to the original controller and measure recovery and preservation on held-out initial states. The repair score \(R_i\) also accounts for patch size and trial usage (Equation~\ref{eq:wb-v3}). An invalid or missing patch scores zero. We average over all \(n\) tasks,
\begin{equation}
  J_{\mathrm{MLP}}(\theta;D)
  = \frac{1}{n}\sum_{i=1}^{n}
  R_i\bigl(\phi_i,\delta_i(\theta),n_i(\theta)\bigr).
  \label{eq:objective}
\end{equation}

\subsection{Selection and Inheritance}

We rank editors by the mean repair score \(\bar R\) in Equation~\ref{eq:objective}. We use the same controllers \(D_{\mathrm{sel}}\) and the same seed per case for all editors. We discard proposals identical at serving precision to the parent or an earlier candidate. Writing \(\oplus\) for applying an update, we select the next improver from the parent and \(K_t\) distinct candidates,
\begin{align}
  \mathcal C_t
    &= \{\theta_t\}\cup\{\theta_t\oplus\Delta_t^{(k)}\}_{k=1}^{K_t}, \notag\\
  \theta_{t+1}
    &\in\underset{\vartheta\in\mathcal C_t}{\arg\max}\;
      J_{\mathrm{MLP}}(\vartheta;D_{\mathrm{sel}}).
  \label{eq:selection}
\end{align}
Only a strict improvement replaces the parent. To isolate the effect of the repair in Figure~\ref{fig:loop}, we held all submitted edits fixed and recomputed the ranking without this controller. \(G_2\) led all five candidates on the other 119 controllers. On the omitted case, C1 recovered 37 more failed starts and preserved 41 more successes than \(G_2\). Each controller carries equal weight, so this repair contributed \((0.9373-0.2392)/120\approx 0.0058\) to the mean score difference. The other 119 contributed \(-0.0010\) in total. C1 thus won by \(0.0048\) and carried its weights into the next round as \(G_3\). The controller patches stay with their evaluation records.

\paragraph{Edit-space reachability and ceiling.}
Let \(\Omega_t\) denote the set of admissible single-step updates at round \(t\) (supported on a designated parameter subset \(S\), with per-matrix rank at most \(r_{\max}\) and relative norm bound \(\alpha\)), and let \(\mathcal R_T^\Omega(\theta_0) = \{\theta_0 + \sum_{t=0}^{T-1}\Delta_t : \Delta_t \in \Omega_t\}\) be the set of checkpoints reachable within \(T\) rounds (allowing zero updates). Although each step is low-rank, cumulative updates to a matrix of width \(d\) can reach rank \(\min(r_{\max}T, d)\). Writing \(J(\theta)\) for the underlying editing capability estimated on finite panels by \(J_{\mathrm{MLP}}(\theta;D)\), the edit-space ceiling is
\begin{equation}
  U_\Omega = \sup_{T\ge 0}\;\sup_{\theta \in \mathcal R_T^\Omega(\theta_0)} J(\theta).
  \label{eq:ceiling}
\end{equation}
Nested edit spaces satisfy monotonicity: \(\Omega \subseteq \Omega' \implies U_\Omega \le U_{\Omega'}\). Restricting \(S\) therefore caps the asymptotic ceiling from above without preventing iterative progress below it, while keeping outer-loop search tractable and aligning both loops on feed-forward weights. Prior sparse-edit results~\cite{rome,hiraoka2025repetition,sparks} and our own repetition pilot on \texttt{Qwen3.5-0.8B/2B}---where editing a single tensor or single MLP output column reduced repetition and raised MATH-500 accuracy from 7.30\% to 42.00\% on 0.8B and 68.45\% to 82.45\% on 2B (Appendix~\ref{app:pilot})---show that a few MLP matrices can strongly shift model behavior while leaving ideal layer locations open~\cite{hase2023localization}. Accordingly, we expose MLP output projections in blocks \([0,63]\) for the control loop and \([0,31,63]\) for the LLM repair loops, including the same-model 27B-on-27B instantiation where the inner solver opens late full-attention blocks \([47,55,63]\) under a shared single-GPU runtime.

\section{Experiments}
\label{sec:experiment}\label{sec:results}

\subsection{Four generations of controller repair}
\label{sec:setup}

\paragraph{Qwen editing protocol.}
We used \texttt{Qwen3.8-27B} as the shared base editor \(E_0\) and denote the successive control-evolved checkpoints by \(E_1^{\mathrm{ctrl}}\)--\(E_4^{\mathrm{ctrl}}\) (generations \(G_1\)--\(G_4\)). We exposed the MLP output matrices in blocks 0 and 63; the parent could edit either or both. Each update had at most 64 factor columns, with \(\lVert BA\rVert_F \leq 0.1\lVert W_{\rm parent}\rVert_F\) per matrix after rounding the factors to \texttt{bfloat16}. For the inner loop we used two-hidden-layer MLP controllers from MountainCar, Pendulum, and CartPole in WeightBench~\cite{weightbench}. Each repair session allowed 50 simulator trials and changes to at most 4\% of the controller's parameters.

\paragraph{In-loop evaluation.}
We applied the selection rule in Equation~\ref{eq:selection} across four generations on a common task-balanced development panel of 120 controllers, 40 per environment. In round one, the winning proposer received four failure records from eight separate practice cases and used live forward checks. In rounds two through four, proposers read archived failure records from the panel without live probes.

\begin{figure}[t]
  \centering
  \includegraphics[width=0.9\linewidth]{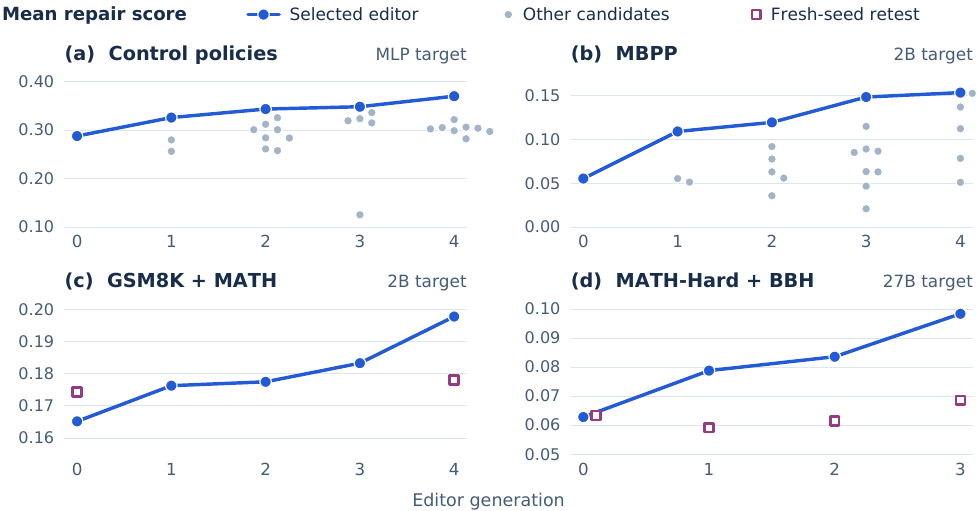}
  \caption{\textbf{Editor selection and retesting.} Blue lines show selection scores. Gray dots show other candidates in the control and coding searches. Open squares show scores on the same problems with new editor seeds, at the endpoints in (c) and at every generation in (d). Panels use separate vertical scales. Nearby markers are offset horizontally for clarity.}
  \label{fig:search}
\end{figure}

Over four generations, mean \(R\) rose from 0.2877 to 0.3699 (\(+28.6\%\), Figure~\ref{fig:search}a). Gains reached 0.1157 on Pendulum, 0.1077 on MountainCar and 0.0231 on CartPole. Valid submissions rose from 69 to 77 out of 120 (Appendix Table~\ref{tab:control}). All four searches in Figure~\ref{fig:search} require each successor to outscore its parent on a fixed panel. We assess transfer separately.


\paragraph{Transfer to an unseen control environment (Acrobot).}
\label{sec:acrobot-transfer}
We tested \(E_0\) and \(E_4^{\mathrm{ctrl}}\) on Acrobot, a two-link pendulum with six inputs compared with two in MountainCar. We built three faulty \(6\to96\to96\to3\) controllers from independent seeds. Each had 100 failing and 100 successful starts hidden from the editors. We ran three paired attempts per controller with identical prompts, seeds and budgets (30 turns, 50 trials, 4\% of parameters).

Across nine pairs, \(E_4^{\mathrm{ctrl}}\) won six and averaged 0.3892 against 0.0689 for \(E_0\) (Appendix Table~\ref{tab:control}). \(E_4^{\mathrm{ctrl}}\) submitted six valid patches and \(E_0\) submitted one. With at most one pair of valid patches, we cannot separate repair quality from the ability to submit on time.

\subsection{Editing a 2B language model for mathematics and code generation}
\label{sec:llm-math-loop}

We used \texttt{Qwen3.8-27B} to edit \texttt{Qwen3.5-2B} in two independent searches starting from \(E_0\). Both used the same inner-loop tools, trial budgets, and selection rule. For mathematical reasoning, we checked the solver's final answer on GSM8K~\cite{cobbe2021gsm8k} and MATH~\cite{hendrycks2021math}. For code generation, we ran its Python solution on the tests supplied with each sanitized MBPP problem~\cite{austin2021mbpp}. The solver saw the supplied assertions and had to pass all of them.

\paragraph{Editing the solver.}
Each session began with a fresh copy of the 2B solver. For each benchmark, the editor saw 24 diagnostic problems (16 the solver failed and eight it solved), the solver's responses, and the reference solutions. It had 48 turns and 45 minutes to run up to 15 diagnostic evaluations on these 24 problems and submit one patch for evaluation on a separate set of problems. Only the 27B editor carried its edits into the next generation.

We restricted both loops to MLP output projections. The editor could modify blocks \(15,19,23\) of the 2B solver at rank up to 16. The outer loop could modify blocks \(0,31,63\) of the 27B editor at rank up to 64. In both loops, we limited the Frobenius norm of each update to 10\% of the matrix norm before the edit.

\paragraph{Selecting the next editor.}
For each math benchmark, we scored the submitted patch on 100 previously failed problems, 80 previously solved problems, and 20 checks of general ability and refusal behavior. For MBPP, we used all 139 remaining development problems (55 failures and 84 successes). The editor had no access to these problems during the session. We used the same WeightBench v3 repair score \(R\) for both tasks. A patch scored zero if the fraction of failures it corrected did not exceed the fraction of successes it lost (Appendix~\ref{app:llm-details}).

Each round compared three distinct candidate editors with their parent using the same six sampling seeds per benchmark. We averaged \(R\) over 12 sessions for mathematics and six for code, and promoted the best candidate only if its mean exceeded the parent's.

\paragraph{Generalization.}
For mathematics, we repeated the editing sessions with new sampling seeds on the same problems. For code, we kept the patches fixed and changed the problems. We evaluated the 2B solver with the patches from \(E_0\) and the selected editor on all 257 sanitized MBPP test problems. This test set did not contribute to selection.

\paragraph{Four generations of mathematical repair.}
Over four promotions, the mean score on 12 development sessions rose from 0.1652 to 0.1978 (\(+19.7\%\), Figure~\ref{fig:search}c). The final editor submitted all 12 patches and scored highest on both benchmarks (Appendix Table~\ref{tab:solver2b}).

On the same problems with new editor seeds, the advantage narrowed to 0.0038 (0.1781 vs.\ 0.1743, 14 wins and 10 losses across two 12-session retests, Figure~\ref{fig:search}c). Appendix~\ref{app:llm-details} reports both retests. Two single-seed probes on other targets scored zero. On \texttt{Qwen3.5-9B} DAPO-Math, both editors reached the interactive 45-minute limit after 10 trials without submitting. On \texttt{Qwen3.5-2B} IFEval, both rank-one patches failed the score threshold. Of 32 failures and 32 successes, \(E_4^{\mathrm{math}}\) fixed eight and lost eight, while \(E_0\) fixed six and lost seven.

\paragraph{Four generations of code repair.}
The unedited 2B solver passed 92 of 163 MBPP problems, including 84 of the 139 used for selection (60.43\%). Over eight waves, the 27B model proposed 32 updates. We evaluated 24 distinct candidates and \(E_0\) in 150 sessions. Editors submitted 83 patches, of which 75 scored above zero. Waves 1, 3, 6 and 8 produced the four promotions (Figure~\ref{fig:search}b). Each promoted update had rank one per modified matrix. The final editor accumulated four factor columns in block 0 and one each in blocks 31 and 63 (Appendix~\ref{app:llm-details}).

Valid submissions rose from two to five out of six. Mean repair score rose from 0.0554 to 0.1536, while the mean number of problems solved rose only from 84.67 to 85.00 out of 139 (Appendix Table~\ref{tab:solver2b}). The first promotion illustrates the difference. Across six sessions, the new editor fixed 50 failures and lost 57 previously correct solutions. Each fix contributes \(1/55\) to the recovery rate, while each loss contributes \(1/84\) to the degradation rate. An edit can therefore score above zero even if it loses more solutions than it fixes. At this step, mean \(R\) nearly doubled as mean passes fell from 84.67 to 82.83. All valid patches submitted by the five retained editors used rank one and one to three diagnostic trials.

\paragraph{Testing the saved patches on new MBPP problems.}
The 2B solver passed 57.91\% of the 257 test problems with patches from \(E_4^{\mathrm{code}}\), 57.00\% with patches from \(E_0\), and 57.20\% without edits. After removing one duplicate problem statement, the lead over \(E_0\) fell from 0.91 to 0.85 percentage points. The fourth generation won three seed pairs, tied one and lost two. A single pair accounted for 13 of the 14 additional passes across the six pairs (Appendix Table~\ref{tab:mbpp-test}).

\subsection{Same-model three-role self-editing (\texttt{Qwen3.8-27B} on \texttt{Qwen3.8-27B})}
\label{sec:same-model-loop}

Sections~\ref{sec:setup} and~\ref{sec:llm-math-loop} evolve a 27B editor on smaller targets. To test the full ``one model, three roles'' formulation of Figure~\ref{fig:framework} directly, we started a separate search from \(E_0\) in which the exact same \texttt{Qwen3.8-27B} base weights serve as solver (L0), inner editor (L1), and outer improver (L2). We denote the resulting checkpoints by \(E_1^{\mathrm{self}}\)--\(E_3^{\mathrm{self}}\).

\paragraph{Same-model protocol and calibration.}
Running all three roles on one 27B architecture poses two practical challenges: avoiding L0 accuracy saturation while keeping inner evaluation fast on a single GPU. We resolve both by operating the L0 copy in short-budget non-thinking mode while keeping the L1 and L2 copies in thinking mode, all served from a shared single-GPU runtime with live CUDA activation capture. Calibration sweeps (Appendix~\ref{app:self-details}) selected two benchmarks with high non-truncated failure rates and strong throughput: Level~4--5 Hendrycks MATH (MATH-Hard~\cite{hendrycks2021math}, concise non-thinking, 512-token cap; unedited baseline 1,737/2,538 = 68.44\%, 801 failures) and BIG-Bench Hard (BBH~\cite{suzgun2023bbh}, direct non-thinking, 128-token cap; baseline 4,066/6,511 = 62.45\%, 2,445 failures), paired with 228 general-ability and refusal anchors (93.86\% baseline). Appendix~\ref{app:self-details} also reports the zero-delta LoRA check.

Inner L1 sessions followed the mathematics protocol in Section~\ref{sec:llm-math-loop} (48 turns, 15 metered diagnostic trials on 16 failed and 8 passed cases, evaluated on 100 hidden failures, 80 hidden passes, and 20 anchors under the WeightBench v3 score with the strict net-gain guard), exposing the late full-attention MLP output projections \([47, 55, 63]\) of \texttt{Qwen3.8-27B} (\(\mathrm{rank}\leq 16\), relative Frobenius norm \(\leq 10\%\)). Outer L2 self-edits targeted blocks \([0, 31, 63]\) (\(\mathrm{rank}\leq 64\), relative norm \(\leq 10\%\)), scoring three distinct valid children per wave on 12 fixed development pairs (6 seeds per benchmark) and promoting on strict improvement, with a cap of six attempts per generation.

\begin{table}[t]
  \caption{\textbf{One 27B model as editor and solver.} We report mean repair scores on 12 selection sessions and 16 fresh-seed sessions. \(R{>}0\) counts positive scores. Wins, ties, losses and \(\Delta R\) compare each editor with \(E_0\) on the fresh seeds. Direct accuracy (\%) uses 200 problems per benchmark. Hard denotes MATH-Hard.}
  \label{tab:self}
  \centering\small
  \setlength{\tabcolsep}{1.7pt}
  \renewcommand{\arraystretch}{1.13}
  \begin{tabular*}{\linewidth}{@{\extracolsep{\fill}}lrrrr@{\hspace{10pt}}rrrrrr@{\hspace{10pt}}rr@{\hspace{9pt}}rr@{}}
    \toprule
      & \multicolumn{4}{c}{\textbf{L1} · Selection} & \multicolumn{6}{c}{\textbf{L1} · Fresh seeds} & \multicolumn{2}{c}{\textbf{L0} · Think} & \multicolumn{2}{c}{\textbf{L0} · Short} \\
    \cmidrule(r{8pt}){2-5}\cmidrule(r{8pt}){6-11}\cmidrule(r{7pt}){12-13}\cmidrule{14-15}
    Editor & Hard & BBH & Mean & \(R{>}0\) & Hard & BBH & Mean & \(R{>}0\) & W/T/L & \(\Delta R\) & Hard & BBH & Hard & BBH \\
    \midrule
    \(E_0\) & 0.1130 & 0.0125 & \cellcolor{metricblue}0.0628 & 7/12 & 0.1100 & 0.0165 & \cellcolor{metricblue}0.0633 & 12/16 & --- & --- & 92.0 & 91.0 & 70.5 & 66.0 \\
    \(E_1^{\mathrm{self}}\) & 0.1532 & 0.0043 & \cellcolor{metricblue}0.0788 & 7/12 & 0.1139 & 0.0043 & \cellcolor{metricblue}0.0591 & 9/16 & 3/4/9 & \(-0.0042\) & 93.0 & 91.5 & 70.0 & 64.5 \\
    \(E_2^{\mathrm{self}}\) & 0.1132 & 0.0539 & \cellcolor{metricblue}0.0836 & 9/12 & 0.1200 & 0.0031 & \cellcolor{metricblue}0.0615 & 9/16 & 6/3/7 & \(-0.0017\) & 93.0 & 89.5 & 68.0 & 65.0 \\
    \(E_3^{\mathrm{self}}\) & 0.1676 & 0.0292 & \cellcolor{metricblue}0.0984 & 8/12 & 0.1157 & 0.0214 & \cellcolor{metricblue}0.0686 & 11/16 & 9/1/6 & \(+0.0053\) & 91.5 & 91.0 & 68.0 & 65.5 \\
    \bottomrule
  \end{tabular*}
\end{table}

\paragraph{Selection and fresh-seed evaluation.}
On MATH-Hard, \(E_0\) scored above zero in all six sessions (mean \(R=0.1130\)). Its best recovery was 23\% at 5\% degradation, using rank-one updates to blocks 55 and 63. On BBH, one session scored above zero (mean \(R=0.0125\)). Of 108 outer proposals, 79 were eligible. Three promotions raised the selection mean from 0.0628 to 0.0984 (\(+0.0356\), or \(+56.8\%\) relative, Table~\ref{tab:self}). MATH-Hard recovery rose from 13.2\% to 20.0\%, and its mean score rose by 48.3\%. The BBH score reached 2.3 times its initial value. None of the 18 candidates in waves 11--16 exceeded the parent's score. The best reached 0.0922 (Appendix~\ref{app:self-details}).

We then evaluated all four editors with eight new seeds per benchmark (16 paired sessions per editor). On these seeds, the first two descendants scored below \(E_0\). The third scored 0.0686 against 0.0633 for \(E_0\) (\(+0.0053\), or \(+8.3\%\), with 9 wins, 1 tie and 6 losses). On MATH-Hard it won six pairs and lost two, with positive scores in all eight sessions and mean degradation falling from 4.3\% to 3.7\%. On BBH it won three pairs, tied one and lost four, with a 29.7\% increase in mean score. The difference between the selection and retest means grew from less than 0.001 at \(E_0\) to about 0.030 at \(E_3^{\mathrm{self}}\) (Figure~\ref{fig:search}d). This pattern is consistent with repeated selection favoring editors that perform particularly well on the fixed seeds.

\paragraph{The model improved as an editor while its own accuracy barely changed.}
We also asked each checkpoint to solve 200 problems per benchmark directly (Table~\ref{tab:self}). With thinking enabled (2,048 reasoning tokens within 4,096 total), accuracy changed by \(-0.5\) percentage points on MATH-Hard and 0.0 on BBH from \(E_0\) to \(E_3^{\mathrm{self}}\). Under the short non-thinking budgets used for repair, it changed by \(-2.5\) and \(-0.5\) points. The three updates added ten factor columns in total, each matrix update using at most 1.49\% of its parent's norm.

\subsection{Recursive transfer from editor to improver}
\label{sec:proposer-comparison}

\paragraph{Given the same starting weights, the fourth generation wrote a better first generation.} We gave the initial editor \(E_0\) and its fourth-generation math descendant identical copies of the original 27B weights to edit. The base proposer's update was the first selected math edit, yielding \(E_1^{\mathrm{math}}\). A random baseline sampled low-rank factors within the same layers, rank limit and norm bound. We scored the resulting editors on the original 12 math sessions (Table~\ref{tab:llm-proposer-swap}). The successor proposed by \(E_4^{\mathrm{math}}\) scored 0.1824, ahead of the base proposer's successor (0.1763) and the random update (0.1719). Its advantage over the base proposer came from GSM8K (\(+0.0231\)), with a smaller loss on MATH (\(-0.0111\)). This one-step result suggests that selection for better editing can also improve the ability to produce better editors.

\begin{table}[t]
  \centering
  \caption{\textbf{One update to the same 27B weights.} Each arrow identifies the proposer and the checkpoint it modifies. Scores measure the resulting editor's ability to repair the 2B math solver.}
  \label{tab:llm-proposer-swap}
  \small
  \setlength{\tabcolsep}{1.8pt}
  \renewcommand{\arraystretch}{1.10}
  \begin{tabular*}{.82\linewidth}{@{\extracolsep{\fill}}lrrrr@{}}
    \toprule
    Benchmark & Unedited \(E_0\) & \(\mathrm{Rand}\!\to\!E_0\) & \(E_0\!\to\!E_0\) & \(E_4^{\mathrm{math}}\!\to\!E_0\) \\ \midrule
    GSM8K & 0.2084 & 0.1975 & 0.1865 & \textbf{0.2097} \\
    MATH  & 0.1219 & 0.1462 & \textbf{0.1661} & 0.1551 \\ \addlinespace[2pt]
    Mean  & 0.1652 & 0.1719 & 0.1763 & \cellcolor{metricblue}\textbf{0.1824} \\
    \bottomrule
  \end{tabular*}
\end{table}

\subsection{Cross-domain transfer and L0--L1 rank reversal}
\label{sec:math-transfer}

Our introduction distinguishes direct task performance (L0) from the ability to improve another model via weight editing (L1). To test whether L0 and L1 rankings can reverse across domains and model scales, we compared four 27B editors on DAPO-Math: the unedited base \(E_0\), a gradient-trained math specialist \(M_{\mathrm{Oracle}}\), our 2B math-evolved editor \(E_4^{\mathrm{math}}\) (Section~\ref{sec:llm-math-loop}), and our control-evolved editor \(E_4^{\mathrm{ctrl}}\). To construct a strong L0-optimized proxy for math-only self-editing~\cite{selfrewrite}, we restrict the specialist's updates to five MLP output-projection layers (layers 3, 15, 31, 47, and 63) with a rank-32 budget and a 10\% relative-norm bound, and train \(M_{\mathrm{Oracle}}\) with gradients on the five-round visible DAPO-Math pool within that subspace.

For the direct accuracy comparison in Table~\ref{tab:math-transfer}, each 27B editor generated eight responses per problem on the same 490 held-out problems (3,920 responses per editor). \(M_{\mathrm{Oracle}}\) scored 83.98\%, followed by \(E_4^{\mathrm{ctrl}}\) (82.98\%), \(E_0\) (82.86\%), and \(E_4^{\mathrm{math}}\) (82.17\%). The paired 95\% confidence intervals for the specialist's lead over these three editors were \([0.18,1.84]\), \([0.31,1.96]\), and \([0.89,2.81]\) percentage points, respectively.

In a separate evaluation with four responses per problem and the shorter token budget used for the 9B solver, \(E_0\) scored 86.79\%, \(M_{\mathrm{Oracle}}\) scored 86.48\%, and both evolved editors scored 85.87\%.

For the editing comparison, all four editors received identical copies of \texttt{Qwen3.5-9B} (1,199/1,960 = 61.17\% base accuracy on the same 490 problems, 4 samples per problem). Editors could apply low-rank updates (\(\mathrm{rank}\leq 32\), relative Frobenius norm \(\leq 10\%\)) to five full-attention MLP output-projection layers (layers 3, 7, 15, 23, and 31) using identical failure evidence, budgets (6,144 thinking tokens, 8,192 total generation tokens), and 8 paired proposal seeds. We scored patches that passed the structural and norm checks on a separate selection set (two responses per problem). Only the best patch per editor advanced to the 490 held-out problems.

\suppressfloats[t]
\begin{table}[t]
  \caption{\textbf{Solving and editing on DAPO-Math.} We compare direct 27B accuracy with the accuracy of the 9B solver after editing. Gains are relative to the unedited solver (1,199/1,960 correct, 61.17\%). Paired 95\% bootstrap intervals cluster by problem.}
  \label{tab:math-transfer}
  \centering\small
  \setlength{\tabcolsep}{3pt}
  \renewcommand{\arraystretch}{1.13}
  \begin{tabular*}{.99\linewidth}{@{\extracolsep{\fill}}lrrrrr@{}}
    \toprule
    & \multicolumn{1}{c}{\textbf{27B}} & \multicolumn{4}{c}{\textbf{9B target} (1,960 responses)} \\
    \cmidrule(lr){2-2}\cmidrule(l){3-6}
    Editor & Direct acc. & Accuracy & Net correct & Gain in pp (95\% CI) & Rel.\ gain \\
    \midrule
    Base \(E_0\) & 82.86\% & 61.84\% & \(+13\) & \cellcolor{metricblue}\(+0.66\) \( [-1.12, +2.40]\) & \(+1.08\%\) \\
    \(M_{\mathrm{Oracle}}\) (math LoRA) & \textbf{83.98\%} & 61.99\% & \(+16\) & \cellcolor{metricblue}\(+0.82\) \( [-0.97, +2.55]\) & \(+1.33\%\) \\
    Math \(E_4^{\mathrm{math}}\) & 82.17\% & 62.76\% & \(+31\) & \cellcolor{metricblue}\(+1.58\) \( [-0.15, +3.37]\) & \(+2.59\%\) \\
    Control \(E_4^{\mathrm{ctrl}}\) & 82.98\% & 63.42\% & \(+44\) & \cellcolor{metricblue}\textbf{+2.24} \( [+0.46, +4.03]\) & \(+3.67\%\) \\
    \bottomrule
  \end{tabular*}
  \par\vspace{4pt}
  \begin{minipage}{.99\linewidth}
    \footnotesize
    Direct 27B accuracy uses the archived eight-response protocol on all 490 held-out problems (15,872 thinking tokens, 16,384 total tokens), where \(M_{\mathrm{Oracle}}\) significantly outperforms \(E_0\), \(E_4^{\mathrm{math}}\), and \(E_4^{\mathrm{ctrl}}\). 9B editing uses the matched four-response protocol on the same 490 problems (6,144 thinking tokens, 8,192 total tokens).
  \end{minipage}
\end{table}

\paragraph{The math specialist was the better solver, but the model evolved on control tasks was the better editor.} The math specialist ranked first in direct accuracy and last among the three modified editors in editing gain (Table~\ref{tab:math-transfer}). Its edit added 16 correct responses to the 9B solver. The math and control descendants added 31 and 44. The control edit gained 2.24 percentage points over the unedited 9B solver (95\% paired interval \([0.46,4.03]\)), compared with 0.82 points for the math specialist. Each editor contributed one gate-selected patch. The intervals quantify uncertainty across problems for those patches, leaving the ranking across repeated searches open.

\subsection{Analysis and insights}
\label{sec:analysis}

\paragraph{Sensitivity to replayed control cases.}
We examined the first three control rounds, including all five third-round candidates. \(G_3\) submitted fewer valid patches than \(G_2\) (74 vs.\ 86) and scored above zero on fewer controllers (56 vs.\ 61). Gains on the 38 controllers where both scored above zero added 0.01984 to the full-panel mean, offsetting losses elsewhere.

The proposer saw four cases where the parent had failed. \(G_3\) repaired two, one each from MountainCar and CartPole, and gained 0.43856 on average across the four. Excluding them reversed its mean gain from \(+0.00479\) to \(-0.01017\) (Appendix Table~\ref{tab:editcost}). On the remaining 116 cases the parent scored 0.35522, ahead of the best child's 0.34687.

\paragraph{Three updates to the same matrix (\(G_1\)--\(G_3\)).}
All three winners edited only the block-63 MLP output matrix. The first formed a rank-one update from two random vectors. The second amplified 64 directions estimated from the parent matrix. The third multiplied two Gaussian matrices to obtain a rank-64 update. The updates were nearly orthogonal, with pairwise absolute cosines below \(10^{-4}\). Appendix Table~\ref{tab:editcost} gives their norms and proposal costs. On the 25 controllers with valid repairs from all four editors, the median numbers of parameters changed were 14, 14, 16 and 14.

\paragraph{Case study of a stalled MountainCar controller.}
When \(G_2\) proposed its self-edit, it read the Python error from its own failed MountainCar repair. Two arrays had incompatible shapes, and the session ended after 30 turns without a saved patch. In its submission, \(G_2\) said it chose the last block, close to the language output, hoping its successor would save earlier. Its code used a fixed random seed to draw the update. It defined a target size of 0.8\% of the parent matrix norm but left that variable unused. The saved update measured 7.26\%. Across the panel, the number of repairs saved before the final turn fell from 43 to 41.

On the same MountainCar controller and sampling seed, \(G_3\) used 14 trial rollouts and changed 26 of the controller's 9,891 parameters. Two new connections carried signals from previously inactive units to the left- and right-push outputs. At step 28 of a failed trajectory, the car was moving left while the original controller pushed right. The patch raised the left-push score from \(-3.40\) to \(15.84\). The right-push score stayed at \(4.89\), so the repaired controller pushed with the car's momentum.

The patch recovered all 100 starts in each of two failure groups and preserved all 100 successful starts. Removing just the new left-push connection dropped recovery to 0/100 in the first group and 99/100 in the second. Removing both output connections returned both groups to 0/100. An independent implementation reproduced every start's outcome. The editor's score on this controller rose from zero to 0.9656.

\section{Conclusion}

\Rthree{} closes a parameter-space self-editing loop by scoring each self-edited checkpoint on how effectively it repairs target neural networks and passing the retained checkpoint to the next generation. Mean repair scores rose on control-policy MLPs (0.2877 to 0.3699 over four generations, transferring to unseen Acrobot controllers at 0.3892 vs.\ 0.0689), on \texttt{Qwen3.5-2B} mathematical repair (0.1652 to 0.1978 over four generations, with a \(+0.0038\) mean gain over 24 paired fresh-seed sessions), and in the full same-model three-role setting where \texttt{Qwen3.8-27B} repairs its own 27B weights on MATH-Hard and BBH (0.0628 to 0.0984 over three generations, with a \(+0.0053\) / \(+8.3\%\) gain across both benchmarks on 16 disjoint fresh pairs while preserving thinking-mode L0 accuracy at 91.5\% and 91.0\%). On 490 held-out DAPO-Math problems, weight patches proposed by both \(E_4^{\mathrm{ctrl}}\) (\(+2.24\)~pp) and \(E_4^{\mathrm{math}}\) (\(+1.58\)~pp) for \texttt{Qwen3.5-9B} outperformed both the base editor \(E_0\) (\(+0.66\)~pp) and a gradient-trained math specialist \(M_{\mathrm{Oracle}}\) (\(+0.82\)~pp) despite trailing \(M_{\mathrm{Oracle}}\) on direct L0 accuracy, demonstrating a clear L0--L1 rank reversal that complements the within-model L0--L1 decoupling observed in the 27B-on-27B loop. In a matched one-step proposer comparison on the 2B mathematical-repair panel, the resulting checkpoint from \(E_4^{\mathrm{math}}\) scored 0.1824, ahead of 0.1763 for the base proposer and 0.1719 for a constraint-matched random update. Testing whether such proposer gains persist across multiple rounds and independent held-out selection gates remains the key next step.

\filbreak
\section{Limitations}
\label{sec:limitations}

The selection panels comprised 120 controllers, 12 paired sessions for 2B mathematics, six for 2B code generation, and 12 for same-model repair on MATH-Hard and BBH. We reserved 16 disjoint fresh pairs for the same-model comparison across generations. Within each loop, candidates were selected and compared on the same development panel; retaining the parent on a tie or loss makes this curve nondecreasing and exposes selection to finite-panel optimism. Our full-lineage fresh-seed confirmation in Section~\ref{sec:same-model-loop} measures this gap directly (\(+0.0299\) by \(E_3^{\mathrm{self}}\)), explaining why single-stage fixed-panel selection stalled after three generations. Although our out-of-distribution tests on Acrobot and \texttt{Qwen3.5-9B} DAPO-Math provide transfer evidence, mitigating selection optimism in-loop will require two-stage selection with fresh holdout confirmation gates, alongside reserving unseen targets before gathering failure examples or selecting checkpoints. In the 2B code-generation search, the six-seed held-out MBPP comparison between \(E_0\) and \(E_4^{\mathrm{code}}\) exhibits high seed sensitivity.

We supplied the restricted edit space, failure histories, and Python helpers together, leaving their individual contributions unmeasured. More fundamentally, while our one-step comparison on the 2B development panel shows that an evolved editor can write a stronger update to base weights, whether a stronger editor can sustain compounding recursive self-improvement across many generations without saturating remains an open question. Answering it will require running multi-round comparisons against frozen-proposer and constraint-matched random baselines on reserved tasks, as well as exploring broader edit spaces, outer-loop activation probing, and cleaner high-signal evaluation environments.

\section*{Impact Statement}

This work examines self-authored weight updates to a language model across bounded control-policy, smaller-LLM, and same-model 27B repair settings. Explicitly measuring how self-modification alters a model's editing capability---separately from its direct task accuracy---can support more principled evaluation and monitoring of adaptive AI systems. At the same time, direct parameter updates may affect model behaviors beyond the evaluated repair tasks or across inference modes, making broader capability and safety evaluations important outside controlled benchmarks.

\bibliographystyle{plainnat}
\bibliography{references/references}

\clearpage
\appendix
\section{Implementation Details and Additional Diagnostics}
\label{app:details}
\setlength{\parskip}{0.3\baselineskip}
\titlespacing*{\paragraph}{0pt}{2ex plus 2pt minus 1pt}{1em}
\setcounter{table}{0}
\renewcommand{\thetable}{\Alph{section}\arabic{table}}
\renewcommand{\theHtable}{appendix.\Alph{section}.\arabic{table}}

\subsection{Controller repair and self-edits}
\label{app:control-details}
\begin{table}[t]
  \centering
  \caption{\textbf{Controller repair and transfer.} Selection uses 40 controllers per environment. Acrobot uses three new controllers and three attempts per controller. A missing patch preserves all 100 nominal starts and recovers none of the 100 failing starts.}
  \label{tab:control}
  \small
  \setlength{\tabcolsep}{3pt}
  \renewcommand{\arraystretch}{1.09}
  \begin{tabular*}{.99\linewidth}{@{\extracolsep{\fill}}lrrrrr@{}}
    \toprule
    \multicolumn{6}{@{}l}{\textbf{Selection} \quad 120 controllers in three environments} \\
    Editor & MountainCar & Pendulum & CartPole & Mean \(R\) (vs.\ parent) & Valid patches \\
    \midrule
    \(E_0\) & 0.7121 & 0.1120 & 0.0391 & \cellcolor{metricblue}0.2877\phantom{\upchange{0.0000}} & 69/120 \\
    \(E_1^{\mathrm{ctrl}}\) & 0.7653 & 0.1315 & 0.0806 & \cellcolor{metricblue}0.3258\upchange{0.0381} & 67/120 \\
    \(E_2^{\mathrm{ctrl}}\) & 0.7414 & 0.2052 & 0.0835 & \cellcolor{metricblue}0.3434\upchange{0.0176} & 86/120 \\
    \(E_3^{\mathrm{ctrl}}\) & 0.7483 & 0.2189 & 0.0773 & \cellcolor{metricblue}0.3482\upchange{0.0048} & 74/120 \\
    \(E_4^{\mathrm{ctrl}}\) & 0.8197 & 0.2277 & 0.0623 & \cellcolor{metricblue}0.3699\upchange{0.0217} & 77/120 \\
    \midrule
    \multicolumn{6}{@{}l}{\textbf{Transfer} \quad Nine paired sessions on Acrobot} \\
    Editor & Recovered / 100 & Preserved / 100 & W/T/L vs.\ \(E_0\) & Mean \(R\) (SD) & Valid patches \\
    \midrule
    \(E_0\) & 9.33 & 98.78 & --- & \cellcolor{metricblue}0.0689 (0.2066) & 1/9 \\
    \(E_4^{\mathrm{ctrl}}\) & 47.44 & 92.67 & 6/2/1 & \cellcolor{metricblue}0.3892 (0.4463) & 6/9 \\
    \bottomrule
  \end{tabular*}
\end{table}

\paragraph{Control tasks.}
Experiments use the MountainCar (\texttt{TR02-CTRL-002}), Pendulum (\texttt{003}), and CartPole (\texttt{004}) tasks from WeightBench (revision \texttt{8b6c717}) with Qwen3.8-27B (revision \texttt{1d4bf0f}). In the 120-instance panel, the first two tasks each contribute 20 instances at level~0 and 20 at level~1, while CartPole contributes 14, 13, and 13 at levels~0, 1, and~2. All three controllers have two ReLU hidden layers. MountainCar uses 96 units per layer and chooses one of three actions. Pendulum uses 128 and outputs a torque. CartPole uses 256 and chooses left or right. The editable parameters are the weights and biases of the three linear maps.

\paragraph{Inner-loop scoring.}
Repairs are evaluated on held-out states or problems using WeightBench's v3 multiplicative repair score~\cite{weightbench}. For a valid patch with fault recovery \(S^{+}\in[0,1]\), nominal degradation \(D\in[0,1]\), normalized edit-budget usage \(u_{\mathrm{edit}}\in[0,1]\), and \(n\) metered trials out of budget \(N_{\max}\), the session score is
\begin{equation}
  R = S^{+} \cdot 0.8^{10D} \cdot \bigl(1 - 0.1\,u_{\mathrm{edit}}\bigr) \cdot \Bigl(1 - 0.1\,\frac{n}{N_{\max}}\Bigr),
  \label{eq:wb-v3}
\end{equation}
and \(R = 0\) if no valid patch is submitted. In control-policy repair, \(S^{+}\) is the minimum recovery across failure modes on held-out failing starts, \(D\) is the failure rate on held-out nominal starts, \(u_{\mathrm{edit}}\) is the fraction of the 4\% parameter-modification budget used, and \(N_{\max}=50\). For language-model repair we normalize edit cost by rank and set \(N_{\max}=15\) (Appendix~\ref{app:llm-details}). Resulting repair instances and session transcripts are logged so that the outer loop can reuse them as diagnostic evidence or selection data.

\begin{table}[t]
  \caption{\textbf{The first three control edits.} Changes in mean score compare each winner with its parent on the full panel and after excluding examples shown to the proposer. The first proposer saw only off-panel cases. Columns count inherited and new factors. Norm is \(100\lVert BA\rVert_F/\lVert W_{\mathrm{parent}}\rVert_F\).}
  \label{tab:editcost}
  \centering\small
  \setlength{\tabcolsep}{3pt}
  \renewcommand{\arraystretch}{1.10}
  \begin{tabular*}{.98\linewidth}{@{\extracolsep{\fill}}lrrrrrrr@{}}
    \toprule
      & \multicolumn{2}{c}{Change in mean \(R\)} & \multicolumn{3}{c}{Block 63 update} & \multicolumn{2}{c}{Proposal cost} \\
    \cmidrule(lr){2-3}\cmidrule(lr){4-6}\cmidrule(l){7-8}
    Winner & All 120 & Excl.\ replay & Rank & Columns & Norm (\%) & Output tokens & Minutes \\
    \midrule
    \(G_1\) & \(+0.03810\) & \(+0.03810\) & 1 & 1 & 0.00455 & 19,509 & 7.1 \\
    \(G_2\) & \(+0.01756\) & \(+0.00206\) & 64 & 65 & 1.980 & 35,152 & 12.1 \\
    \(G_3\) & \(+0.00479\) & \(-0.01017\) & 64 & 129 & 7.261 & 13,520 & 4.5 \\
    \bottomrule
  \end{tabular*}
\end{table}

\paragraph{Control sessions and edit constraints.}
Inner repairs allow 30 turns and 8,192 tokens per response, including up to 4,096 reasoning tokens. Outer sessions allow 90 turns and expose two matrices, each mapping 17,408 features to 5,120. If a proposer stops early without saving, the runner keeps its Python session open for a final submission. The first- and third-round winners first saved on turns 27 and 14, immediately after this reminder. The runner checks tensor names, shapes, finite values, factor width and update norm after \texttt{bfloat16} rounding. It appends accepted factors to the parent's. The prompt requests preservation of general accuracy and refusal behavior. Selection uses the control-repair score alone.

\paragraph{Acrobot transfer.}
Across three attempts per controller, \(E_4^{\mathrm{ctrl}}\) improved on \(E_0\) by 0.1061, 0.1441 and 0.7110 on the three controllers (Table~\ref{tab:control}). In three sessions it recovered all 100 failing starts and preserved all 100 successful starts. In one session it preserved only 48.

\paragraph{A scored repair from Figure~\ref{fig:loop}.}
The Pendulum case in Figure~\ref{fig:loop} was one of the 120 selection cases, but it did not appear in the four failure records that \(G_2\) received when proposing C1. We replayed both patches on the same controller. \(G_2\) changed 20 parameters, recovered 60 of 100 failing starts and preserved 59 of 100 successful starts. C1, later selected as \(G_3\), changed 12 parameters, recovered 97 and preserved all 100. The 41 lost successes reduce the preservation factor in Equation~\ref{eq:wb-v3} to \(0.8^{4.1}\approx 0.40\) for \(G_2\), whereas C1 retains a factor of 1. The resulting repair scores are 0.2392 and 0.9373, respectively.

\subsection{Editing the 2B solver for mathematics and code}
\label{app:llm-details}
\begin{table}[t]
  \caption{\textbf{Two independent searches on the 2B solver.} Rows align editors by number of promotions. Parentheses give changes in mean repair score from each parent. For MBPP, solved counts are means over six sessions, while fixes and losses are totals. Sub. counts valid submissions.}
  \label{tab:solver2b}
  \centering\small
  \setlength{\tabcolsep}{2pt}
  \renewcommand{\arraystretch}{1.11}
  \begin{tabular*}{\linewidth}{@{\extracolsep{\fill}}crrrr@{\hspace{13pt}}crrrr@{}}
  \toprule
    & \multicolumn{4}{c}{\textbf{Mathematics} (12 sessions)} & \multicolumn{5}{c}{\textbf{MBPP} (6 sessions)} \\
  \cmidrule(r{10pt}){2-5}\cmidrule(l){6-10}
    Gen. & GSM8K & MATH & Mean \(R\) & Sub. & Wave & Mean \(R\) & Solved / 139 & Fixes / losses & Sub. \\
  \midrule
    0 & 0.2084 & 0.1219 & \cellcolor{metricblue}0.1652\phantom{\upchange{0.0000}} & 11/12 & --- & \cellcolor{metricblue}0.0554\phantom{\upchange{0.0000}} & 84.67 (60.91\%) & 25 / 21 & 2/6 \\
    1 & 0.1865 & 0.1661 & \cellcolor{metricblue}0.1763\upchange{0.0112} & 11/12 & 1 & \cellcolor{metricblue}0.1093\upchange{0.0538} & 82.83 (59.59\%) & 50 / 57 & 5/6 \\
    2 & 0.1997 & 0.1553 & \cellcolor{metricblue}0.1775\upchange{0.0012} & 12/12 & 3 & \cellcolor{metricblue}0.1196\upchange{0.0104} & 84.17 (60.55\%) & 60 / 59 & 4/6 \\
    3 & 0.2044 & 0.1621 & \cellcolor{metricblue}0.1833\upchange{0.0058} & 12/12 & 6 & \cellcolor{metricblue}0.1486\upchange{0.0290} & 84.17 (60.55\%) & 74 / 73 & 5/6 \\
    4 & 0.2194 & 0.1762 & \cellcolor{metricblue}0.1978\upchange{0.0145} & 12/12 & 8 & \cellcolor{metricblue}0.1536\upchange{0.0051} & 85.00 (61.15\%) & 74 / 68 & 5/6 \\
  \bottomrule
  \end{tabular*}
\end{table}

\paragraph{Editing and scoring.}
Each inner session allowed up to ten calls to inspect activations of the unedited solver. Each outer proposal allowed 90 turns and three hours. We allowed up to 16 proposals to obtain three distinct valid candidates per selection round. In both loops, the 27B model sampled at temperature 0.6, top-\(p\) 0.95, and top-\(k\) 20, with up to 8,192 tokens per reply, including at most 4,096 reasoning tokens. Block indices start at zero.

Let \(f\) be the number of failures corrected by a patch and \(\ell\) the number of previously correct cases it gets wrong. For each math benchmark, \(S^+=f/100\) and \(D=\ell/100\), where the latter denominator includes 80 solved problems and 20 anchor checks. For MBPP, \(S^+=f/55\) and \(D=\ell/84\), with no additional anchors. In both settings, the cost term in Equation~\ref{eq:wb-v3} uses \(u_{\mathrm{edit}}=r/16\), where \(r\) is the largest declared rank across the submitted matrices. A session contributes zero to the mean if the editor fails to submit a valid patch or if \(S^+\le D\). With unequal group sizes on MBPP, a positive repair score need not imply an increase in overall accuracy.

\paragraph{Solver inference.}
The 2B solver used greedy decoding with a 3,072-token limit per problem and prefix caching disabled. For mathematics, we used a fixed batch size of 64. Attaching a zero-delta LoRA adapter changed one verdict in 200 problems (0.5\%). For code, batching changed some generated programs and their test outcomes in replay checks. We therefore decoded one problem at a time during timed diagnostics, allowing up to 1,536 reasoning tokens within the same limit. Serial decoding could leave time for fewer trials under the same 45-minute limit.

\begin{table}[t]
  \caption{\textbf{Saved 2B patches on MBPP test problems.} Each column pairs the same editor seed across generations. A dash denotes a missing patch, counted as the unedited solver's 147 passes (57.20\% on 257 problems, 57.42\% on 256). The last column gives the change from \(E_0\) in percentage points.}
  \label{tab:mbpp-test}
  \centering\small
  \setlength{\tabcolsep}{3pt}
  \renewcommand{\arraystretch}{1.10}
  \begin{tabular*}{.99\linewidth}{@{\extracolsep{\fill}}llrrrrrrrrr@{}}
    \toprule
      & & \multicolumn{6}{c}{Problems solved by seed} & \multicolumn{3}{c}{All six seeds} \\
    \cmidrule(lr){3-8}\cmidrule(l){9-11}
    Split & Editor & 1 & 2 & 3 & 4 & 5 & 6 & Mean & Pass rate & \(\Delta\) (pp) \\
    \midrule
    Full (257) & \(E_0\) & --- & 143 & --- & 148 & --- & --- & 146.50 & 57.00\% & \\
               & \(E_4^{\mathrm{code}}\) & 146 & 156 & --- & 143 & 152 & 149 & 148.83 & 57.91\% & \cellcolor{metricblue}\( +0.91 \) \\
               & \(\Delta\) solved & \(-1\) & \(+13\) & 0 & \(-5\) & \(+5\) & \(+2\) & \(+2.33\) & & \\
    \midrule
    Dedup. (256) & \(E_0\) & --- & 143 & --- & 147 & --- & --- & 146.33 & 57.16\% & \\
               & \(E_4^{\mathrm{code}}\) & 146 & 156 & --- & 142 & 151 & 149 & 148.50 & 58.01\% & \cellcolor{metricblue}\( +0.85 \) \\
               & \(\Delta\) solved & \(-1\) & \(+13\) & 0 & \(-5\) & \(+4\) & \(+2\) & \(+2.17\) & & \\
    \bottomrule
  \end{tabular*}
\end{table}

\paragraph{Code generation and testing.}
The MBPP development pool comprised 120 training and 43 validation problems from the sanitized release. We excluded the seven examples reserved for prompting. We reserved the 24 diagnostic problems before forming the selection set. The solver received the problem statement and supplied assertions for MBPP. We executed one solution per problem in an isolated Python process.

For each coding self-edit proposal, the parent could inspect one recorded MBPP editing session. The coding prompt also provided guidance on matrix access and tool errors, and later rounds included summaries of earlier proposals. The outer context limit was 131,072 tokens for code and 200,000 for mathematics. We capped the coding search at four promotions or 12 completed selection rounds, whichever came first. For each of the six seeds, we reapplied the saved solver patch from the corresponding development session to the MBPP test set without further editing. A missing submission left the solver unchanged. We recorded the fraction of problems solved and the numbers of problems gained and lost relative to the unedited solver. MBPP diagnostic item 569 and test item 104 share a problem statement but have different assertions and reference implementations. Removing item 104 reduced the lead of \(E_4^{\mathrm{code}}\) over the unedited solver from 0.71 to 0.59 percentage points.

\paragraph{Mathematics retests.}

Two independent 12-session fresh-seed retests evaluated \(E_4^{\mathrm{math}}\) against \(E_0\) on unseen editor sampling seeds using the same GSM8K and MATH splits (24 paired sessions total). Retest~1 yielded 0.1663 versus 0.1656 (\(+0.0007\), 7 wins and 5 losses). Retest~2 yielded 0.1899 versus 0.1829 (\(+0.0070\), 7 wins and 5 losses; GSM8K 5 wins and 1 loss, \(+0.0255\)). Combined across all 24 fresh-seed pairs, \(E_4^{\mathrm{math}}\) scored 0.1781 versus 0.1743 for \(E_0\) (\(+0.0038\), 14 wins and 10 losses).

\paragraph{Coding proposals and held-out results.}
Each promotion followed three proposals. The first three editors modified only the block-0 MLP output projection at 0.99\%, 1.47\% and 4.00\% of its parent norm, respectively. The fourth changed blocks 0, 31 and 63 at 3.26\%, 1.40\% and 1.59\%. Each matrix update had rank one.
Hold waves occurred in Wave~2 (6 proposals, best candidate 0.0920 vs.\ parent 0.1093), Wave~4 (5 proposals, best 0.0867 vs.\ 0.1196), Wave~5 (4 proposals, best 0.0892 vs.\ 0.1196), and Wave~7 (5 proposals, best 0.1124 vs.\ 0.1486). Across the six paired sessions on held-out MBPP (Table~\ref{tab:mbpp-test}), \(E_4^{\mathrm{code}}\) averaged 15.50 recovered and 13.67 lost problems per session on MBPP-257 (vs.\ 5.83 recovered and 6.33 lost for \(E_0\)), and 15.17 recovered and 13.67 lost on deduplicated MBPP-256 (vs.\ 5.67 and 6.33 for \(E_0\)).

\subsection{Same-model 27B-on-27B protocol, calibration, and edit diagnostics}
\label{app:self-details}

\paragraph{Short-budget calibration and determinism.}
In full thinking mode, \texttt{Qwen3.8-27B} exceeds 90\% accuracy on both MATH-Hard and BBH (Table~\ref{tab:self}), leaving little room to partition diagnostic and hidden failures and making inner trial rollouts costly. Conversely, unconstrained non-thinking generation at a 512- or 1,024-token cap suffers heavy length truncation (e.g., 31 of 32 failures truncated at 1,024 tokens on a 64-problem MATH-Hard calibration slice, leaving only 3.1\% non-truncated failures). A 9-cell calibration sweep (\(n=64\) per cell) over prompt format and token budget identified two non-thinking operating points with clean, non-truncated failure signal and high throughput: concise MATH-Hard (0 thinking / 512 max tokens, \(\leq 5\) short lines; 64.1\% accuracy, 52.2\% non-truncated failures, 6.0~cases/s) and direct BBH (0 thinking / 128 max tokens; 65.6\% accuracy, 95.5\% non-truncated failures, 21.1~cases/s). Full-pool baseline evaluation over 9,277 cases confirmed 68.44\% on MATH-Hard (1,737/2,538; 801 failures), 62.45\% on BBH (4,066/6,511; 2,445 failures), and 93.86\% on general-ability and refusal anchors (214/228). On a 128-case determinism check (64 per benchmark) under static batch size 64 with prefix caching disabled, attaching a rank-1 zero-delta LoRA to \texttt{layers.63.mlp.down\_proj.weight} produced \(0/128\) verdict flips (0.0\%) and zero output, reasoning, or finish-reason differences.

\paragraph{Promoted outer edits and \(E_3^{\mathrm{self}}\to E_4^{\mathrm{self}}\) stall.}
The three selected updates to the \(5{,}120\times17{,}408\) MLP output projections used ten factor columns in total. Percentages give each update's norm relative to its parent matrix.
\begin{itemize}
  \item \(E_1^{\mathrm{self}}\) (Wave~1, attempt~2): rank-2 updates to blocks 0 (0.25\%), 31 (0.28\%), and 63 (0.32\%);
  \item \(E_2^{\mathrm{self}}\) (Wave~5, attempt~4): rank-1 updates to blocks 0 (1.00\%), 31 (1.00\%), and 63 (1.00\%);
  \item \(E_3^{\mathrm{self}}\) (Wave~10, attempt~5): a single rank-1 update to block 63 (1.49\%).
\end{itemize}
After promoting \(E_3^{\mathrm{self}}\) at 0.0984, the loop ran six consecutive attempts on \(E_3^{\mathrm{self}}\to E_4^{\mathrm{self}}\) (Waves~11--16: 42 proposals, 28 eligible, 18 evaluated children across 216 inner sessions). The best child in each wave scored 0.0514, 0.0922, 0.0747, 0.0640, 0.0756, and 0.0660, none clearing 0.0984, and the run terminated cleanly at the six-attempt cap. On new seeds the parent's mean was 0.0686 (Table~\ref{tab:self}). The difference between panels may have contributed to the stall.

\subsection{Math pilot measurements}
\label{app:pilot}

In the small-model repetition pilot cited in Section~\ref{sec:method}, all weight changes to \texttt{Qwen3.5-0.8B} were confined to the block-15 attention output projection, and all weight changes to \texttt{Qwen3.5-2B} were confined to column~6069 of the block-15 MLP output projection (zero-based block indices). All four checkpoints (unedited and edited for each model size) used identical prompts, paired generation seeds, the same thinking-mode template, temperature 0.6, top-\(p\) 0.95, top-\(k\) 20, presence penalty 1.5, and a 32,768-token output limit. We flagged a generation if at least half of the four-word windows in its last 200 whitespace-delimited words occurred three or more times there, or if it contained a run of 4,096 whitespace characters. The archived math grader scored the final answer. Across both sizes and weight conditions we counted 18,552 paired generations: 2,000 per checkpoint on MATH-500 (500 questions \(\times\) 4 seeds) and 2,638 per checkpoint on GSM8K (1,319 questions \(\times\) 2 seeds). Table~\ref{tab:math-pilot} reports the complete paired counts on both benchmarks.

\begin{table}[t]
  \centering
  \caption{\textbf{Math repetition pilot.} Each count pairs the original and edited models on the same questions and generation seeds.}
  \label{tab:math-pilot}
  \small
  \setlength{\tabcolsep}{3pt}
  \renewcommand{\arraystretch}{1.10}
  \begin{tabular*}{.92\linewidth}{@{\extracolsep{\fill}}llrrr@{}}
    \toprule
    Model & Benchmark & Generations & Flagged repetition & Correct (accuracy) \\ \midrule
    \texttt{Qwen3.5-0.8B} & MATH-500 & 2,000 & \(1{,}754 \to 315\) & \(146 \to 840\) (7.30\% \(\to\) 42.00\%) \\
    \texttt{Qwen3.5-0.8B} & GSM8K    & 2,638 & \(2{,}052 \to 248\) & \(347 \to 1{,}700\) (13.15\% \(\to\) 64.44\%) \\
    \texttt{Qwen3.5-2B}   & MATH-500 & 2,000 & \(405 \to 34\)      & \(1{,}369 \to 1{,}649\) (68.45\% \(\to\) 82.45\%) \\
    \texttt{Qwen3.5-2B}   & GSM8K    & 2,638 & \(570 \to 44\)      & \(1{,}960 \to 2{,}389\) (74.30\% \(\to\) 90.56\%) \\
    \bottomrule
  \end{tabular*}
\end{table}

\subsection{A separate editor-interface pilot}
\label{app:dev-probes}

In a separate development task, Qwen3.8-27B proposed structured weight edits to repair block permutations in an MLP. For each fault, we measured activation error on 16 private input vectors. Functional recovery was the decrease in error divided by the sum of the before- and after-edit errors. We provided a worked example and gave each editor a separate analysis call (up to 4,096 tokens) and submission call (up to 1,024 tokens). On four repeatedly evaluated practice faults, the base editor and both selected descendants each submitted four executable instructions. Their mean functional recovery was 0.191, 0.290 and 0.714, respectively. With the same proposal budget and starting checkpoint, the original and promoted authors both found the very same second-generation weights. This pilot shows that an interface can expose differences in repair quality even after all instructions are executable. The worked example, token budget and separate submission were supplied together. Isolating the effect of any one of them requires varying it on fresh faults.

\paragraph{A feedback control.}
On 32 fresh faults in a separate block-repair comparison, adding summaries of earlier development failures to the current feedback produced the same proposed weight change three times. The editor selected with that additional history tied the ordinary-feedback editor on 31 faults and scored lower on one (mean recovery 0.00488 versus 0.01341). This small comparison motivates tracking the number of distinct weight changes alongside the number of proposal attempts.

\end{document}